\documentclass[10pt,twocolumn,letterpaper]{article}

\usepackage{wacv}              %

\usepackage{amsthm}
\usepackage{tikz}
\newtheorem{theorem}{Proposition}
\newcommand{\method}{{DynaSlice}}

\definecolor{wacvblue}{rgb}{0.21,0.49,0.74}
\usepackage[pagebackref,breaklinks,colorlinks,allcolors=wacvblue]{hyperref}
\usepackage{mathrsfs}
\usepackage{wrapfig}
\usepackage[normalem]{ulem}

\def\wacvPaperID{335} %
\def\confName{WACV}
\def\confYear{2027}

\title{\method{}: Multi-Class 4D Neural SDF Reconstruction \\ from Dynamic Cross Sections}

\author{
\normalsize
  Thomas Walker$^{1}$\thanks{These authors contributed equally to this work.}
  \thanks{This work was supported by the EPSRC grant EP/T517847/1}
  \quad
  \normalsize João Paulo Lima$^{2,*}$
  \quad
  \normalsize Diana Aldana$^3$
  \quad
  \normalsize Oisín Nolan$^4$
  \quad
  \normalsize Salvatore Esposito$^1$
  \quad
  \normalsize Tiago Novello$^3$
  \\
  \vspace{0.2cm}
  $^1$ \small{University of Edinburgh}\quad
  $^2$ \small{UFRPE}\quad
  $^3$ \small{IMPA}\quad
  $^4$ \small{Eindhoven University of Technology}
}

\begin{document}
\maketitle
\begin{abstract}
Surface reconstruction from planar cross-sections is a long-standing problem in medical imaging and scientific visualization. 
Because observations are sparse in both space and time, with no data between slicing planes, 4D reconstruction is underconstrained and susceptible to spurious surfaces, while standard point-cloud and interpolation-based methods often produce laddering artifacts and temporally inconsistent geometry.
Recent implicit neural representation (INR) approaches effectively recover static surfaces from sparse slices, but their extension to \textit{dynamic}, \textit{multi-class} settings remains unexplored.
We propose \textbf{\method{}}, an INR framework that reconstructs 4D signed distance fields (SDFs) directly from temporal slices. \method{} represents evolving geometry as a \emph{single}, multichannel 4D neural SDF parameterized by a sinusoidal network (SIREN). Joint optimization across space and time eliminates the need for per-frame fitting and explicit surface correspondences. We show that SIRENs smoothly interpolate across space and time, enabling coherent surface evolution between observations. To stabilize reconstruction in unobserved intervals, we introduce explicit \textit{temporal frequency control}, which reduces high-frequency temporal oscillations while preserving spatial detail. The multichannel formulation simultaneously reconstructs multiple structures within a unified INR, whose shared parameters capture common spatiotemporal features. Experiments on synthetic and real medical data show that \method{} improves geometric accuracy while training orders of magnitude faster than existing approaches.
\end{abstract}
    
\section{Introduction}

Reconstructing surfaces from planar cross-sections is a long-standing problem in computer vision and graphics, with applications in medical imaging~\cite{liu_surface_2008, jacobs20083d, geiger1993three} and manufacturing~\cite{castellan2000use}. Typically, CT/MRI/Ultrasound scans are segmented by a doctor or an automated algorithm to produce a set of shape boundaries on arbitrarily oriented planes. Recovering a coherent surface is challenging due to the sparse and non-uniform sampling of the target surface. Classical approaches relying on interpolation~\cite{bajaj1996, barequet1994, boissonnat2007, bermano_arbitrary} result in noticeable stair-casing artifacts and slicing discontinuities. Similarly, out-of-the-box point-cloud reconstruction methods often fail due to the data sparsity between planes~\cite{walker2025crosssdf, sawdayee2023orex}.

\begin{figure}[!t]
    \centering
    \includegraphics[width=\linewidth]{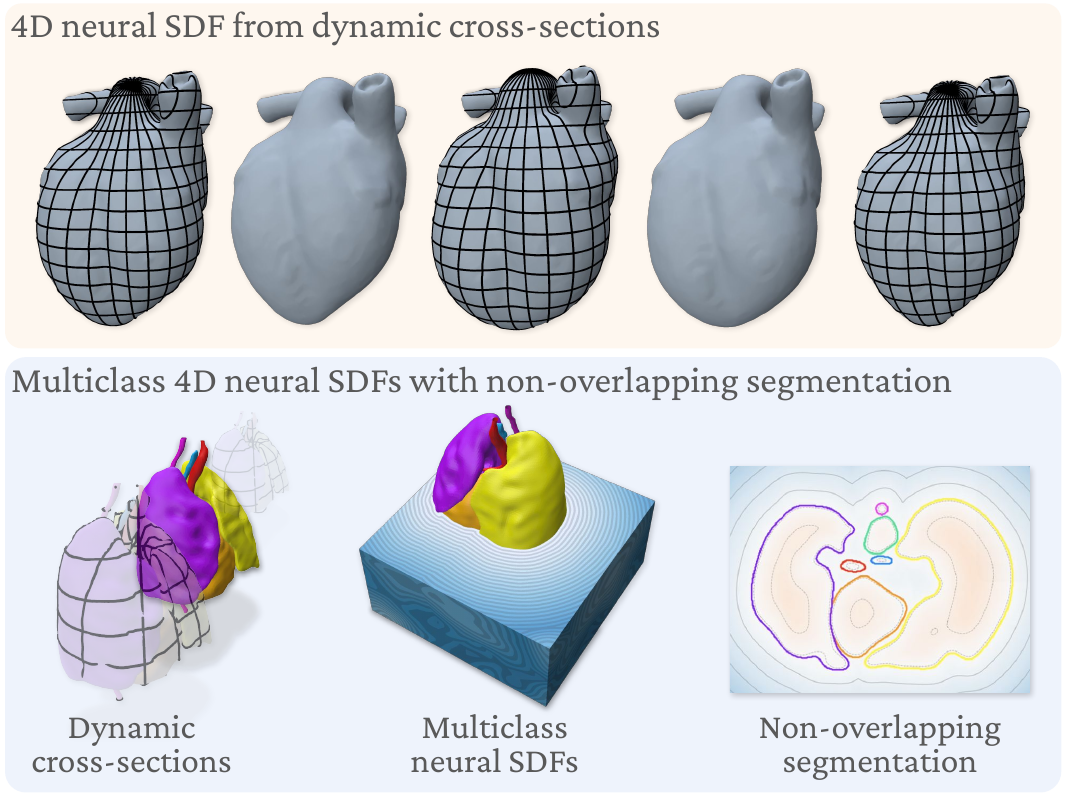} 
    \vspace{-0.4cm}
    \caption{We present \textbf{\method{}}, a robust INR framework for reconstructing 4D neural SDFs from sparse, unorganized dynamic cross-sections (top). By parameterizing the scene as a unified multi-channel neural SDF with explicit temporal frequency control, our method enables coherent surface evolution over time and produces continuous multi-structure segmentations without requiring explicit frame-to-frame correspondences (bottom).}
    \label{fig:teaser}

    \vspace{-0.4cm}
\end{figure}

Recent bespoke approaches use implicit neural representations (INRs), such as neural signed distance functions (SDFs), and perform well in reconstructing surfaces from cross-sections~\cite{sawdayee2023orex, walker2025crosssdf}. 
However, these approaches focus on reconstructing \emph{static} geometry~\cite{sawdayee2023orex,walker2025crosssdf, chenguaranteed, barequet1994}. Extending cross-sectional reconstruction to \emph{dynamic} settings, where the surface evolves over time, remains an open problem. In this setting, data-sparsity along both the time and slicing axes presents a significant challenge. Cross-sectional scanning of dynamic surfaces is common in medical imaging, for example capturing breathing and cardiac cycles~\cite{yuan2023myo4d}. In these contexts, potentially arbitrary cross-section orientations occur according to the acquisition procedure, e.g. in 3D ultrasound \cite{fenster2011three} or cineMRI \cite{bloomer2001cine}, or due to re-slicing as a post-process, where non-parallel slices lead to improved visualization and easier segmentation of the target~\cite{orlando2020automatic, qiu2014prostate}.

In practice, medical segmentations are often \textit{multi-class}, including several simultaneous 4D organ sequences that must be reconstructed consistently over time. A na\"ive approach might be to apply existing static methods, such as CrossSDF~\cite{walker2025crosssdf} or OReX~\cite{sawdayee2023orex}, independently to each organ and timestep, and interpolating the resulting fields across the temporal dimension. However, this strategy quickly becomes impractical: for clinical sequences with tens of time steps, reconstructing each organ individually requires hours of computation per frame~\cite{walker2025crosssdf}, or days per-organ. Consequently, na\"ively extending static SDF approaches to multi-organ, multi-frame reconstruction does not scale efficiently and motivates the need for methods that jointly model spatial and temporal correlations across all structures.

We introduce \method{}, a framework for reconstructing \emph{4D surfaces} directly from dynamic 2D cross-sections (see \autoref{fig:teaser}). Our method represents surface evolution as a multi-class 4D neural SDF defined over space and time, with individual structures encoded channel-wise in the network output. To address the challenge of sparsity, we leverage the expressive power of SIREN networks~\cite{sitzmann2020implicit} while introducing an explicit temporal frequency band-limiting mechanism. Unlike standard SIRENs, which treat space and time identically, our approach separates the temporal dimension and constrains its spectral content according to the temporal sampling rate. By doing so, the network captures the appropriate level of temporal detail without destabilizing optimization or introducing oscillations, resulting in smooth and stable surface evolution.
Experiments show that \method{} outperforms state-of-the-art methods for dynamic surface reconstruction, producing high-fidelity 4D surfaces that are free of staircase artifacts and temporal inconsistencies.
In summary, \textbf{our contributions} are:
\begin{itemize}
\item A novel 4D neural SDF framework for reconstructing dynamic surfaces directly from temporal 2D cross-sections.
\item A frequency-controlled sinusoidal representation that separately limits spatial and temporal frequencies, ensuring stable and accurate surface evolution.
\item A multi-channel SDF enables the simultaneous reconstruction of multiple structures within a single implicit field, allowing efficient and accurate 3D reconstruction from multi-class medical segmentations.
\item We show that \method{} achieves higher reconstruction fidelity compared to state-of-the-art methods, producing temporally smooth surfaces without staircase artifacts.
\end{itemize}
\section{Related works}

\textbf{Implicit neural representations (INRs)}~\cite{sitzmann2020implicit,xie2022neural} have emerged as a powerful method for encoding geometry as occupancy functions~\cite{occupancynets} or SDFs~\cite{deepsdf, gropp2020implicit, novello2022exploring, schirmer2024geometric, yang2021geometry, da2026m}, enabling high-quality reconstruction from 3D supervision. Sinusoidal networks~\cite{sitzmann2020implicit} replaced standard activations with periodic functions that act as a smooth interpolator across all input coordinates, recovering fine geometric detail that standard coordinate networks fail to capture. Multi-resolution hash encodings ~\cite{instantngp, feng2026sasnet} and random Fourier feature embeddings~\cite{fourierfeatures} provide complementary mechanisms for overcoming this bias. Neuralangelo~\cite{neuralangelo} and NeuS2~\cite{wang2023neus2} combine multi-resolution hash grids with neural surface rendering, achieving state-of-the-art dense reconstruction from multi-view imagery. Data-driven methods such as POCO~\cite{poco} improve scalability by computing per-point latent codes via point convolutions, enabling reconstruction across both object and scene scales. Without explicit awareness of the planar acquisition geometry, coordinate networks interpret the inter-slice space between contours as freely reconstructible space, forcing the surface normals to align with the slicing planes and producing the well-known laddering artifact: reconstructed geometry collapses toward a stack of independent discs rather than a coherent volumetric surface~\cite{sawdayee2023orex, walker2025crosssdf}.

\vspace{0.2cm}
\noindent\textbf{Surface reconstruction from planar observations} is a long-standing problem in medical and geospatial imaging, where anatomy or terrain is represented through a sequence of annotated slices~\cite{boissonnat2007, barequet1994, bajaj1996}. Early approaches establish correspondences between contours on neighboring planes and explicitly interpolate between them, leading to clear laddering artifacts. Recently, optimization-based formulations have recast cross-sectional reconstruction as an implicit surface-fitting problem. OReX~\cite{sawdayee2023orex} demonstrated that neural representations can infer smooth, continuous geometry directly from contour supervision, avoiding interpolation artifacts. CrossSDF~\cite{walker2025crosssdf} extended this by using hash-grid encodings and specialized loss functions to capture finer anatomical structures such as blood vessels. However, these approaches do not account for two prevalent modalities of medical imaging data: temporal sequences and multi-class anatomical segmentation. We propose a method that jointly models both from cross-sectional inputs.

\vspace{0.2cm}
\noindent\textbf{4D surface reconstruction.}
Classical level set methods~\cite{osher1988fronts, osher2004level} represent moving interfaces as the zero level set of a time-varying scalar field, but rely on hand-crafted vector fields and dense volumetric grids, which make it difficult to learn from data. DynamicFusion~\cite{newcombe2015dynamicfusion} and Fusion4D~\cite{dou2016fusion4d} instead use learned warp fields over single- and multi-view RGB-D streams, respectively. OccupancyFlow~\cite{niemeyer2019occupancyflow} extends occupancy networks~\cite{occupancynets} to 4D using a continuous vector field integrated with a neural ODE~\cite{neuralode}, recovering deforming surfaces from point-cloud sequences with implicit correspondences. NeRF-based methods brought deformable reconstruction to monocular video. D-NeRF~\cite{pumarola2021dnerf}, Non-Rigid NeRF~\cite{tretschk2021nonrigid}, and Nerfies~\cite{nerfies} parameterise per-scene deformations as learned warps into a canonical frame, while HyperNeRF~\cite{hypernerf} adds an ambient slicing surface to accommodate topological changes. CaDeX~\cite{lei2022cadex} further decouples shape from motion through homeomorphic maps, enabling cross-instance generalisation, while CanFields~\cite{canfields} handles arbitrary-length sequences of uncorrelated point clouds using a diffeomorphic motion flow in a fully unsupervised setting. NISE~\cite{nise} is trained on $\mathbb{R}^3\times\mathbb{R}$ under the level set equation, with a data term at $t{=}0$ and an unsupervised PDE term. Sang~et~al.~\cite{sang2025implicit} couple a modified level set equation and Eikonal constraints with a volume-preserving vector field, and 4Deform~\cite{sang20254deform} extends this approach to sequences using physical and geometric regularisation for free-topology interpolation. All of these methods require 3D geometry to be directly observable through point clouds, depth maps, or images. None addresses the recovery of a 4D surface from sparse planar cross-sections, where the only inputs are 2D contours on discrete planes.
\section{DynaSlice}
\label{sec:method}
\begin{figure}[ht]
    \centering
    \includegraphics[width=\linewidth]{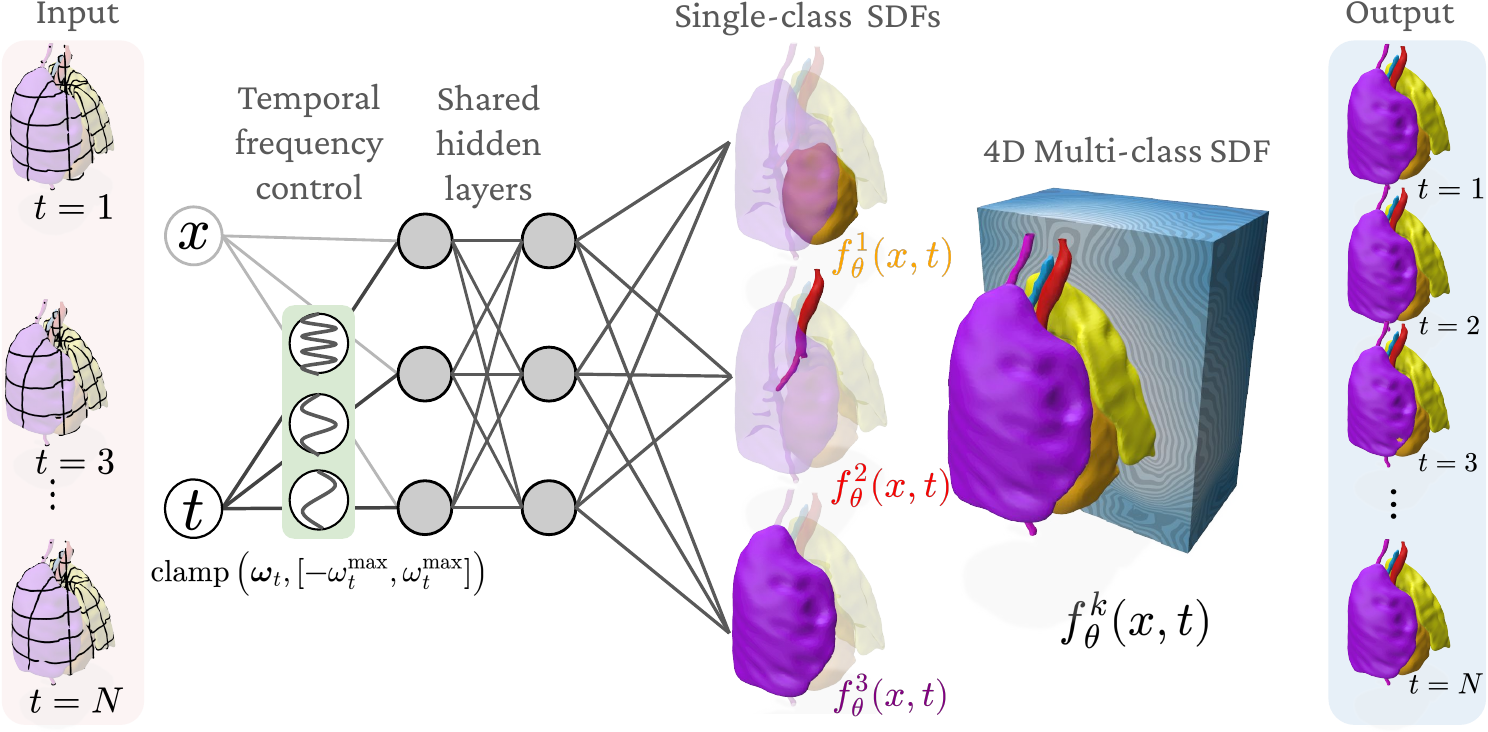} 
    \caption{\textbf{Overview of \method{}.}
From sparse annotated temporal cross-sections, \method{} learns a \emph{single} space--time (4D) multi-class neural SDF $f_\theta^k(\mathbf{x},t)$ with shared hidden layers and explicit temporal frequency control (clamped $\omega_t$). The unified model is optimized jointly over all timesteps, producing temporally coherent surface evolution and non-overlapping multi-structure reconstructions at inference time.}
    \label{fig:overview}
\end{figure}

\method{} (see~\cref{fig:overview}) models evolving geometry as a continuous 4D neural SDF parameterized by a SIREN~\cite{sitzmann2020implicit}. \method{} consists of three components: i) a \textit{temporal frequency control} module addresses the asymmetric sparsity of spatial and temporal supervision by limiting the temporal frequency spectrum during training; ii) an \textit{orientation consistency loss} encourages correct inside–outside classification of the implicit surface; iii) a \textit{multi-class} output layer enables the simultaneous reconstruction of multiple structures by predicting multiple SDFs within a single network.

\subsection{Problem Statement}
Our objective is to reconstruct $K$ unknown evolving surfaces $\{S_t^k\}$ over time from temporal 2D cross-sections of $K$ anatomical structures. 
For each timestep $t_i$, we are given a set of cross-sections $\mathcal{C}_i = \{C^1_i, \dots, C^{K}_i\}$, where each $C^k_i$ is set of cross-sections of the corresponding surface $S_{t_i}^k$.
\method{} represents the dynamic multi-class geometry implicitly on the zero-level set of a single multi-channel time-dependent neural SDF, $$f : \mathbb{R}^3 \times [0,T] \rightarrow \mathbb{R}^K.$$ That is, the $k$-th coordinate function $f^k(\cdot, t_i)$ represents the SDF evolution of $S_{t}^k$. For clarity of exposition, we first present the network and loss details for a \emph{single SDF class} ($K\!=\!1$, with $f : \mathbb{R}^3 \!\times\! [0,1] \!\rightarrow \!\mathbb{R}$) in the following two subsections before extending the formulation to the full multi-class model in \cref{sec:multiclass}.

\subsection{Temporal Frequency Control}
\label{sec:architecture}
We propose learning a time-dependent INR for modeling $f$ with explicit temporal band-limiting according to the time sampling rate.
We modify the first layer of a SIREN~\cite{sitzmann2020implicit} to control the bandlimit of each input coordinate independently, which is crucial for stabilizing space--time reconstruction from sparse temporal slices. Specifically, we parameterize $f_\theta$ as a composition of $d{+}1$ layers:
\begin{equation}\label{e-siren}
\begin{split}
f_\theta(\mathbf{x}, t) &= \mathbf{L} \circ \mathbf{S}^d \circ \cdots \circ \mathbf{S}^0(\mathbf{x}, t), \\
\mathbf{S}^i(\mathbf{y}) &= \sin\!\big(\mathbf{W}^i\mathbf{y} + \mathbf{b}^i\big),
\end{split}
\end{equation}
where $\mathbf{W}^i$ and $\mathbf{b}^i$ are the weights and biases,
$\mathbf{L}$ is an affine layer, and $(\mathbf{x},t)$ concatenates the
spatial / temporal inputs.

\paragraph{Space--time frequency disentanglement.}
A key ingredient of \method{} is controlling the temporal bandlimit independently from the spatial one. We achieve this by separating the spatial and temporal frequency components in the \emph{first} layer. Let $\boldsymbol{\omega} := \mathbf{W}^0$ and $\boldsymbol{\varphi} := \mathbf{b}^0$ be the input frequencies and phase shifts. We decompose the frequencies as $\boldsymbol{\omega} = [\boldsymbol{\omega}_{\mathbf{x}}, \boldsymbol{\omega}_t]$, such that the input embedding becomes:
\begin{equation}\label{e-input-layer}
\mathbf{S}^0(\mathbf{x},t) = \sin\!\big(\boldsymbol{\omega}_{\mathbf{x}}\mathbf{x} + \boldsymbol{\omega}_t t + \boldsymbol{\varphi}\big).
\end{equation}
Standard SIREN initialization samples all entries of $\boldsymbol{\omega}$ from the same range (e.g., $\omega_0=30$\footnote{In SIREN, the first-layer $\mathbf{W}^0$ is initialized in $[-1,1]$ and scaled by a frequency hyperparameter $\omega_0$; here we absorb this scaling into $\mathbf{W}^0$ for notational simplicity.}), which is often adequate for static fitting but problematic in our setting. Because temporal supervision is sparse, large $|\boldsymbol{\omega}_t|$ magnitudes can induce oscillations between observed timesteps. In contrast, \cref{e-input-layer} exposes $\boldsymbol{\omega}_t$ explicitly, allowing us to enforce a temporal bandlimit consistent with the temporal sampling rate while keeping $\boldsymbol{\omega}_{\mathbf{x}}$ large enough to capture spatial detail.

We show that the space--time frequency structure of the input embedding is preserved through layer composition, so the frequency content of any hidden neuron remains determined by the first-layer frequencies~$\boldsymbol{\omega}$. This follows from the amplitude-phase expansion of SIRENs~\cite{novello2025tuning, yuce2022structured}.

\begin{theorem}\label{thm:freq_preservation}
Every hidden neuron of a SIREN admits an expansion as a sum of sinusoidal terms of the form
\begin{equation}\label{eq:freq_expansion}
A\; \sin\!\Big( \langle \mathbf{k}, \boldsymbol{\omega}_{\mathbf{x}} \rangle \mathbf{x} + \langle \mathbf{k}, \boldsymbol{\omega}_t \rangle t + \phi \Big),
\end{equation}
where $\mathbf{k}$ is an integer vector, the phase shift $\phi$ depends only on the biases, and the amplitudes $A$ depend only on the hidden weights of the network.
\end{theorem}
The proof is provided in \cref{sec:proof}. Consequently, Proposition~\ref{thm:freq_preservation} implies that the spatial and temporal frequencies appearing in any layer are \emph{integer combinations} of the first-layer frequencies $\boldsymbol{\omega}_{\mathbf{x}}$ and $\boldsymbol{\omega}_t$, and no new frequencies outside their span are introduced by network depth. Thus, controlling $\boldsymbol{\omega}_t$ in the input layer effectively controls the temporal frequency content of the entire network, even after multiple compositions. This motivates our temporal band-limiting strategy.

\paragraph{Temporal control scheme.}
Let $\Delta t$ denote the typical spacing between annotated timesteps (with time normalized to $[0,1]$). To stabilize interpolation in unobserved intervals, we bound the temporal frequencies in $\boldsymbol{\omega}_t$ using a Nyquist threshold, i.e., $\omega_t^{\max} \propto \pi/\Delta t$. In practice, we initialize $\boldsymbol{\omega}_t$ within $[-\omega_t^{\max}, \omega_t^{\max}]$ and clamp it throughout training, while initializing $\boldsymbol{\omega}_{\mathbf{x}}$ with a standard high-capacity spatial range. Concretely, we use the modified input embedding:
\begin{equation}\label{e-modified-input-layer}
\begin{split}
\sin\!\Big(\boldsymbol{\omega}_{\mathbf{x}}\,\mathbf{x} + \operatorname{clamp}\big(\boldsymbol{\omega}_t, [-\omega_t^{\max}, \omega_t^{\max}]\big)\, t + \boldsymbol{\varphi}\Big),
\end{split}
\end{equation}
where $\omega_t^{\max}\!=\!\!\lambda\omega_{\mathrm{Nyq}}$, with $\lambda\!=\!0.1$ selected empirically
in~\cref{fig:normalized_bandlimit}.
By Proposition~\ref{thm:freq_preservation}, this explicit temporal band-limiting propagates through the network, attenuating high-frequency temporal oscillations and yielding smooth surface evolution without sacrificing spatial detail.

\subsection{Loss Functional}
\label{sec:loss}

To fit the zero-level sets of $f_\theta$ to the input set of temporal 2D slices $\mathcal{C}_i$, we optimize $\theta$ by minimizing a sum of terms that (i) enforce data consistency on the observed cross-sections while resolving the SDF sign ambiguity via in-plane normals, and (ii) regularize the field in space--time to promote SDF validity and suppress spurious zero-crossings in weakly constrained regions. Precisely, we minimize:
\begin{equation}
\begin{split}
\mathcal{L}(\theta) = \sum_i \Big\{ \mathbb{E}_{\mathbf{x} \in \mathcal{C}_i} \Big[ \lambda_s \big| f_\theta(\mathbf{x}, t_i) \big| + \lambda_n\mathscr{N}(\theta) \Big] + \\
\lambda_d\mathscr{D}(\theta) \Big\} + \mathscr{R}(\theta),
\end{split}
\label{eq:loss_total}
\end{equation}
where the first term enforces that the zero-level set matches the input contours. 
The second term enforces \emph{orientation consistency}: at each contour point, the predicted spatial gradient $\nabla_{\mathbf{x}} f_\theta$ should align with the corresponding \emph{in-plane 2D normal} vector $\mathbf{n}_i(\mathbf{x})$ without forcing the field to exactly match the 2D SDF elsewhere.
\begin{equation}
 \mathscr{N}(\theta) = \operatorname{ReLU}\!\big( \langle - \nabla_{\mathbf{x}} f_\theta(\mathbf{x}, t_i), \mathbf{n}_i(\mathbf{x}) \rangle \big)
\label{eq:loss_offl}
\end{equation}

\noindent This penalizes normal inversions that would otherwise flip the SDF sign locally.
The third term $\mathscr{D}$ encourages $f_\theta$ to have values close to the corresponding \emph{in-plane 2D SDF} $\mathbf{f}_i(\mathbf{x})$ at off-surface samples:
\begin{equation}
\mathscr{D}(\theta) = \mathbb{E}_{\mathbf{x} \in \mathrm{\Pi}(\mathcal{C}_i)} (f_\theta(\mathbf{x}, t_i) - \mathbf{f}_i(\mathbf{x}))^2,
\label{eq:loss_sdf2d}
\end{equation}
where $\mathrm{\Pi}(\mathcal{C}_i)$ is the plane that contains $\mathcal{C}_i$. Importantly, $\lambda_d$ is set to be small to encourage the correct sign but allow deviations from 2D SDF labels.
The regularizer $\mathscr{R}$ is evaluated on a set of space--time samples and combines two complementary constraints: (i) an Eikonal penalty that encourages $f_\theta(\cdot,t)$ to behave as a valid SDF, and (ii) a minimum-surface penalty that discourages small SDF magnitudes away from observed slices, reducing accidental zero-crossings. We define:
\begin{equation}
\small
\!\mathscr{R}(\theta) \!= \!\mathbb{E}_{(\mathbf{x},t)} \!\Big[ \lambda_e \big(\|\nabla_{\mathbf{x}} f_\theta(\mathbf{x},t)\| \!-\! 1\big)^2 \!\!+ \lambda_m e^{ -100\,\left|f_\theta(\mathbf{x},t)\right|} \Big].
\label{eq:loss_reg}
\end{equation}
This regularizer stabilizes training and improves interpolation by enforcing SDF structure while reducing spurious zero-level set components far from the observed surface.

\subsection{Multi-Class Model}\label{sec:multiclass}
To represent $K$ anatomical structures simultaneously, we extend the output of the network to produce $K$ SDF values. The final affine layer becomes $\mathbf{W}_{d+1} \in \mathbb{R}^{K \times N_d}$ and $\mathbf{b}_{d+1} \in \mathbb{R}^{K}$, yielding a vector-valued function:
\begin{equation}
f_\theta(\mathbf{x}, t) = \big( f_\theta^1(\mathbf{x}, t), \ldots, f_\theta^K(\mathbf{x}, t) \big) \in \mathbb{R}^K,
\end{equation}
where each component $f_\theta^k$ approximates the SDF of the $k$-th structure. The hidden layers are shared across all classes, allowing the network to learn a common spatiotemporal feature representation from which per-class SDFs are decoded. 

\paragraph{Multi-Class Loss Function.}
Each class $k$ is supervised independently based on its corresponding slice annotations. Given class-specific contours, the total loss is formulated as the sum of the individual class losses:
\begin{equation}
    \mathcal{L}_{\mathrm{total}}(\theta) = \sum_{k=1}^K \mathcal{L}^k(\theta),
\end{equation}
where each term $\mathcal{L}^k$ is defined as in \cref{eq:loss_total}, applied exclusively to the $k$-th output component $f_\theta^k$. The regularization term $\mathscr{R}(\theta)$ acts on all components to jointly enforce SDF validity and suppress spurious zero-crossings across the entire multi-class field.

\paragraph{Non-overlapping segmentation layer.}
The per-class SDFs are not explicitly constrained to produce disjoint regions during training. This allows \method{} to fit to potentially overlapping GT segmentations present in real medical imaging data. Nonetheless, one may wish to obtain a more physically realistic, non-overlapping segmentation at inference time. To do so, we assign each spatial point to the class with the smallest SDF value. By introducing a background class with a constant $f_\theta^0 \equiv 0$, we define the label map as
\begin{equation}\label{eq:argmin}
\ell(\mathbf{x}, t) = \operatorname*{argmin}_{k \in \{0, 1, \ldots, K\}} f_\theta^k(\mathbf{x}, t).
\end{equation}
A point is assigned to structure $k$ when $f_\theta^k$ is the most negative among all classes. The background class ensures that regions where all SDFs are positive (i.e., exterior) are left unlabeled, seamlessly bounding the segmentation to the interior of the union of the zero-level sets. The boundaries between adjacent regions in the argmin partition form surfaces where two classes tie for the minimum. Around these boundaries, $u(\mathbf{x}, t) = \min_k f_\theta^k(\mathbf{x}, t)$ behaves as an unsigned distance field. We give examples of non-overlapping surfaces extracted with this method in \cref{sec:additional}.
\section{Experiments}
\label{sec:exp}

We evaluate \method{} on single and multi-class dynamic SDF reconstruction from sparse cross-sections. 
We compare against adapted static INR baselines and recent cross-sectional reconstruction methods (Orex~\cite{sawdayee2023orex} and CrossSDF~\cite{walker2025crosssdf}) on both synthetic sequences and real medical data. We also compare against CanFields~\cite{canfields} which decouples the canonical shape and deformation field.

\paragraph{Datasets.}
We evaluate on a synthetic benchmark of 5 dynamic single-object sequences with ground-truth 4D geometry, and 6 real multi-organ scans with annotated dynamic cross-sections from The Cancer Imaging Archive~\cite{hugo2016data}. In total, we test on 40 separate dynamic sequences.
The level of deformation observed in the adopted datasets is consistent with that expected in the intended medical application.

Each synthetic sequence consists of a mesh evolving over 37 uniformly spaced time steps. We subsample each sequence by selecting every fourth frame, yielding 10 training time steps. To reflect the common non-parallel segmentation setting in medical imaging~\cite{orlando2020automatic, qiu2014prostate, bloomer2001cine, fenster2011three}, at each time step, we extract cross-sections using rotated planes with uniform rotations around the z-axis and parallel planes uniformly spaced along the z-axis (see the input in~\cref{fig:overview}). We use 15 rotated and 15 parallel slices per time step~for~the Lungs/Heart/Diaphragm, increasing this number to 35 rotated and 35 parallel slices for thinner structures~(Vein~1-2).

For the real medical data, each patient contains a variable number of annotated organs (5–8; see \cref{sec:datasets}). We resample volumetric segmentations onto 20 rotated planes around the z-axis and extract parallel slices by taking every second slice along the z-axis (total count varies per organ).

\begin{figure*}[h!]
\centering
\begin{tikzpicture}
    \node[anchor=south west, inner sep=0, outer sep=0]
        (img) at (0,0) {
        \includegraphics[width=0.9\linewidth]{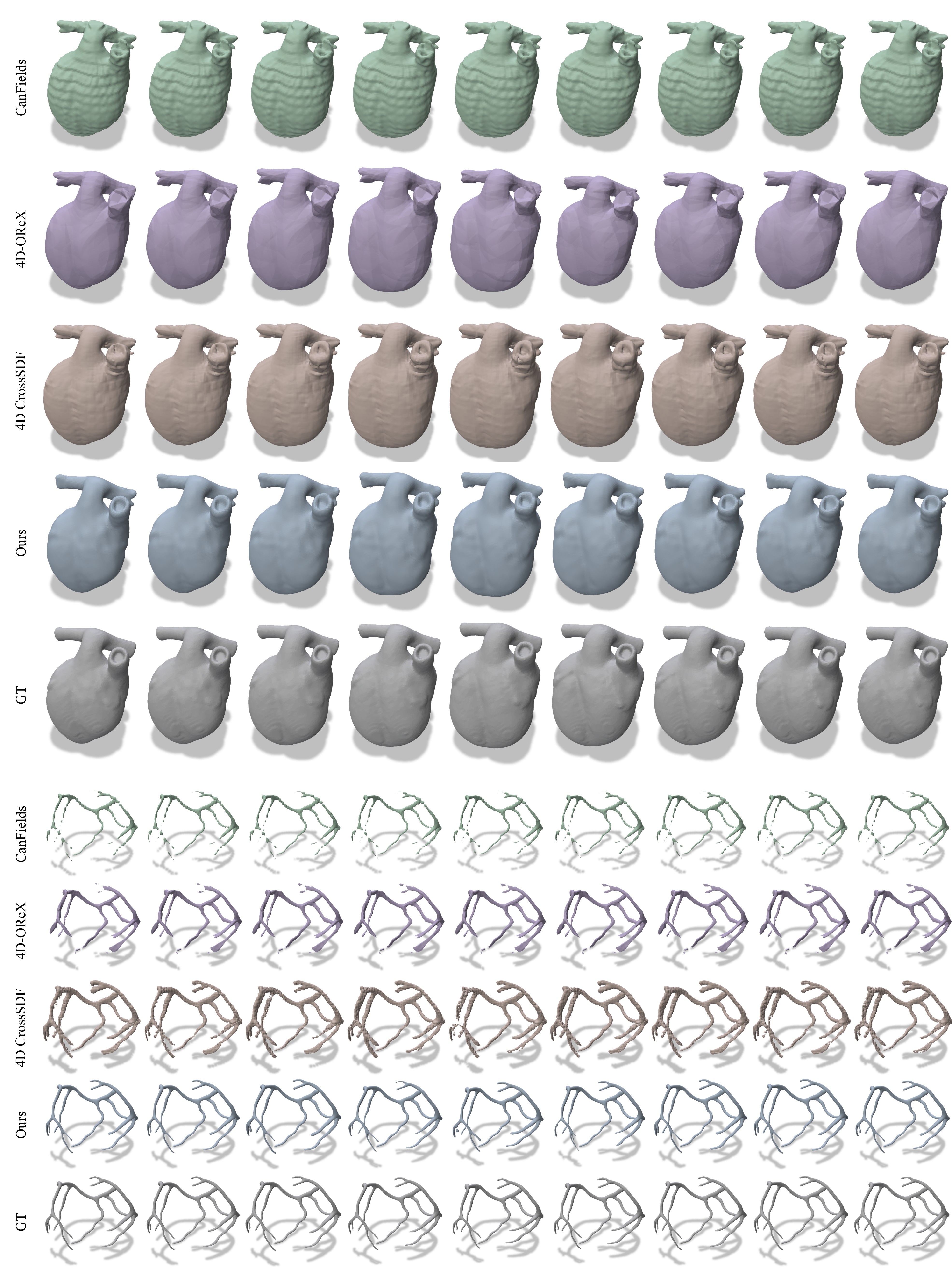}
    };

    \begin{scope}[x={(img.south east)}, y={(img.north west)}]
        \fill[white] (0.005,0) rectangle (0.038,1);

        \tikzset{methodlabel/.style={
            rotate=90,
            font=\footnotesize,
            text=black,
            inner sep=1pt
        }}

        \node[methodlabel] at (0.022,0.940) {CanFields};
        \node[methodlabel] at (0.022,0.820) {4D OReX};
        \node[methodlabel] at (0.022,0.700) {4D CrossSDF};
        \node[methodlabel] at (0.022,0.580) {Ours};
        \node[methodlabel] at (0.022,0.460) {GT};

        \node[methodlabel] at (0.022,0.350) {CanFields};
        \node[methodlabel] at (0.022,0.275) {4D OReX};
        \node[methodlabel] at (0.022,0.200) {4D CrossSDF};
        \node[methodlabel] at (0.022,0.125) {Ours};
        \node[methodlabel] at (0.022,0.050) {GT};
    \end{scope}
\end{tikzpicture}
\caption{\textbf{Qualitative comparison on synthetic sequences.} \method{} achieves superior reconstructions of both thick (Heart, top) and thin (Vein1, bottom) structures. Please see \cref{sec:additional} for more examples.}
\label{fig:qual_synthetic}
\end{figure*}

\begin{figure*}[h!]
\centering
\begin{tikzpicture}
    \node[anchor=south west, inner sep=0, outer sep=0]
        (img) at (0,0) {
        \includegraphics[width=0.78\linewidth]{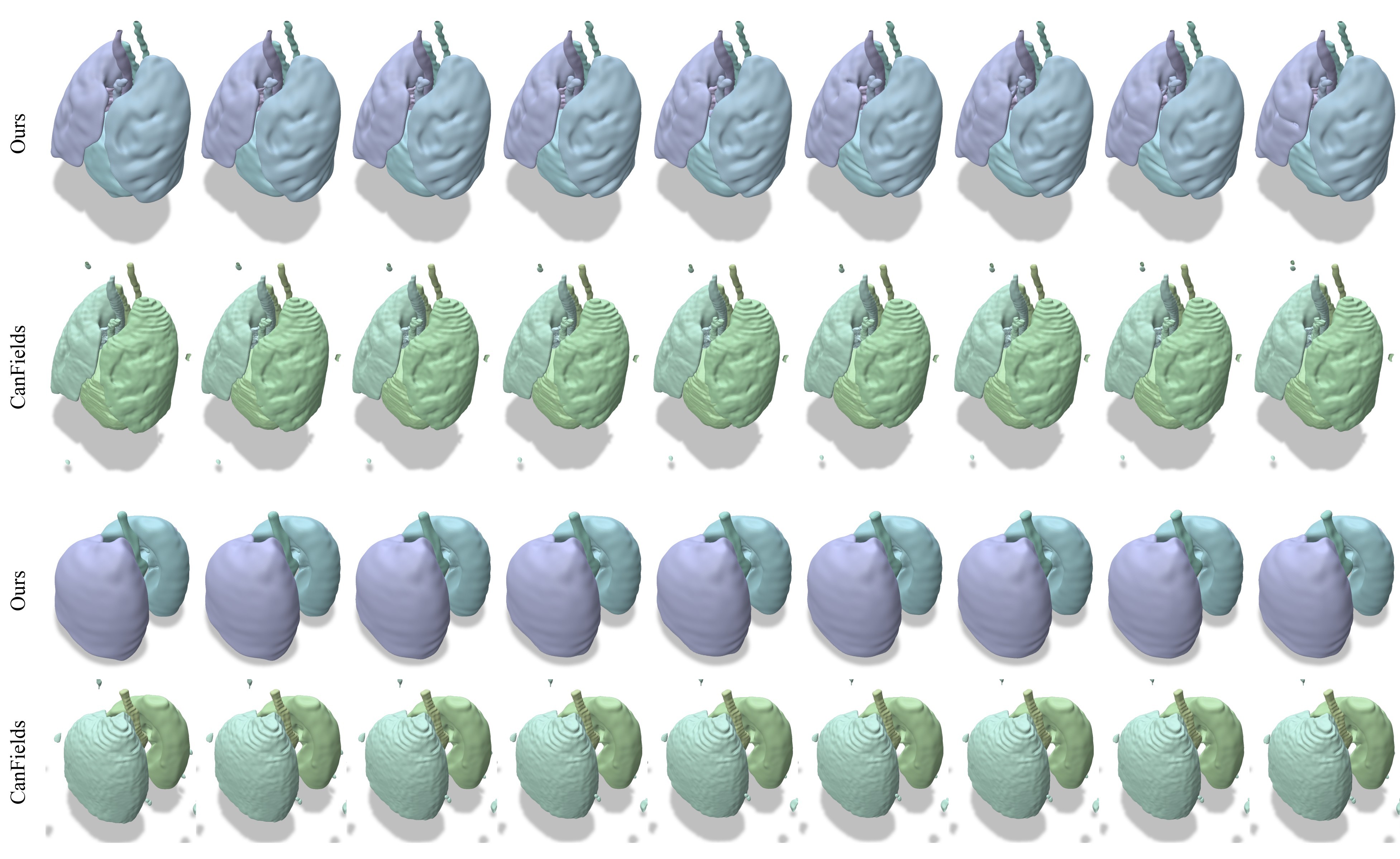}
    };

    \begin{scope}[x={(img.south east)}, y={(img.north west)}]
        \tikzset{methodlabel/.style={
            rotate=90,
            font=\small,
            text=black,
            fill=white,
            inner sep=3pt,
            minimum width=1.6cm,
            minimum height=5mm
        }}

        \node[methodlabel] at (0.017,0.85) {Ours};
        \node[methodlabel] at (0.017,0.58) {CanFields};
        \node[methodlabel] at (0.017,0.31) {Ours};
        \node[methodlabel] at (0.017,0.12) {CanFields};
    \end{scope}
\end{tikzpicture}
\vspace{-0.2cm}
\caption{\textbf{Qualitative multi-structure reconstruction on real medical data.} Compared to CanFields~\cite{canfields}, \method{} reconstructs laddering-free, evolving surfaces with no spurious floaters, here demonstrated on both Patients 101 (top) and 110 (bottom).}
\label{fig:qual_real}
\vspace{-0.2cm}
\end{figure*}

\paragraph{Baselines}
We compare against a recent approach for 4D point-cloud reconstruction~\cite{canfields} to illustrate the failures and artifacts produced by point-cloud-based approaches.
While previous cross-sectional reconstruction methods, such as CrossSDF~\cite{walker2025crosssdf} and OReX~\cite{sawdayee2023orex}, focus on static, single-class structures, we target the more general case of time-dependent, multi-class reconstruction. In this dynamic setting, a baseline that linearly interpolates between static reconstructions over time is impractical, as it requires training a separate model for each class and time step. Consequently, even a modest dataset (e.g., 10 classes over 10 time steps) would require roughly 20 days of training on a single V100 GPU, making such an approach infeasible.
To address this, we test against a na\"ive extension of OReX and CrossSDF to receive time-coordinates as input, which are positionally encoded with the different methods respective strategies (see \cref{sec:baselines} for details). 
We also compare to ``4D SIREN'', a version of our approach  without our temporal frequency control and orientation consistency loss.

\paragraph{Evaluation protocol.}
For synthetic sequences, we evaluate reconstruction quality against the ground-truth 4D meshes. Specifically, we compute Chamfer Distance (CD $\downarrow$) and Intersection over Union (IoU $\uparrow$) at all 37 ground-truth timesteps, and report results averaged over time.

For real sequences, ground-truth 3D meshes are not available. Instead, we adopt a slice-based evaluation by withholding a subset of test cross-sections across both temporal and spatial dimensions. We report 2D IoU on held-out ground truth slices under three settings:
\begin{itemize}
    \item \textbf{Spatial}: seen time steps with novel 2D slice positions; 
    \item  \textbf{Temporal}: novel time steps with slice positions ($z$-values) seen during training;
    \item \textbf{Spatio-temporal}: both novel time steps and novel slice positions.
\end{itemize}
This protocol enables the disentangling of spatial and temporal interpolation performance.
\paragraph{Implementation details.}
\method{} is implemented in PyTorch~\cite{paszke2019pytorch} and trained with Adam~\cite{kingma2014adam}. All networks use $\approx 200K$ parameters and take $\approx 30$ min to train on a single class. For training hyper-parameters and more implementation details, please see \cref{sec:implementation}.

\begin{table*}[h!]
\centering
\caption{\textbf{Quantitative results for single-class reconstruction (synthetic).} 
Comparison of reconstruction accuracy using Chamfer Distance (CD $\times 10^4$) 
and Intersection over Union (IoU) across five anatomical structures. 
\method{} significantly outperforms baselines in 
geometric fidelity while maintaining a training efficiency comparable to 4D SIREN and orders of magnitude faster than optimization-based methods.}
\vspace{-0.2cm}
\label{tab:synthetic_single}
\setlength{\tabcolsep}{3pt}

\resizebox{0.75\textwidth}{!}{
\begin{tabular}{lcccccccccccc|c}
\toprule
\textbf{Method} 
& \multicolumn{2}{c}{Lungs} 
& \multicolumn{2}{c}{Diaphragm} 
& \multicolumn{2}{c}{Heart} 
& \multicolumn{2}{c}{Vein 1} 
& \multicolumn{2}{c}{Vein 2} 
& \multicolumn{2}{c}{Mean} 
& \textbf{Time} \\
\cmidrule(r){2-3} \cmidrule(r){4-5}
\cmidrule(r){6-7} \cmidrule(r){8-9}
\cmidrule(r){10-11} \cmidrule(r){12-13}
\cmidrule(r){14-14}
& CD $\downarrow$ & IoU $\uparrow$ 
& CD $\downarrow$ & IoU $\uparrow$ 
& CD $\downarrow$ & IoU $\uparrow$ 
& CD $\downarrow$ & IoU $\uparrow$ 
& CD $\downarrow$ & IoU $\uparrow$ 
& CD $\downarrow$ & IoU $\uparrow$ 
& Min. $\downarrow$ \\
\midrule
4D OReX 
& 2.34 & 0.722 & 0.732 & 0.930 & 3.56 & 0.936 & 7.69 & 0.605 & 19.3 & 0.379 & 6.73 & 0.714 & 243 \\

4D CrossSDF 
& 10.9 & 0.279 & 0.978 & 0.928 & 1.82 & \textbf{0.971} & 5.84 & 0.596 & 7.58 & 0.401 & 5.43 & 0.635 & 319 \\

CanFields & 14.6 & 0.157 & 1.96 & 0.853 & 4.78 & 0.943 & 6.01 & 0.459 & 3.21 & 0.522 & 6.11 & 0.587 & 93 \\

4D SIREN 
& 6.1 & 0.417 & 2.57 & 0.784 & 12.0 & 0.830 & 2.48 & 0.691 & 2.29 & 0.696 & 5.09 & 0.684 & 31 \\

\midrule
\textbf{\method{}} 
& \textbf{1.58} & \textbf{0.809} 
& \textbf{0.633} & \textbf{0.941} 
& \textbf{1.34} & 0.966 
& \textbf{1.06} & \textbf{0.749} 
& \textbf{1.28} & \textbf{0.750} 
& \textbf{1.18} & \textbf{0.843} 
& \textbf{32} \\
\bottomrule
\end{tabular}
}
\vspace{-0.2cm}
\end{table*}

\begin{table}[h!]
\centering
\caption{\textbf{Real multi-class (MC) dynamic reconstruction.}
Mean performance over all patients. We report 2D IoU $\uparrow$ for spatial (S), temporal (T), and joint spatio-temporal (S-T) consistency, together with average training time per class in minutes (m). \method{} achieves the best reconstruction accuracy across all three evaluation settings while matching the fastest training time.
}
\vspace{-0.3cm}
\label{tab:real_multiclass_avg}
\setlength{\tabcolsep}{6pt}

\resizebox{\linewidth}{!}{
\small
\begin{tabular}{lccc|c}
\toprule
\textbf{Method} 
& \textbf{S} 
& \textbf{T} 
& \textbf{S-T}
& \textbf{Time (m)} \\
\midrule
CanFields & 0.853 & 0.849 & 0.851 & 90\\
4D OReX & 0.872 & 0.875 & 0.875 & 126 \\
4D CrossSDF & 0.895 & 0.879 & 0.882 & 149 \\
Na\"ive MC (indep. SDFs) 
& 0.874 & 0.867 & 0.861 & 34 \\

Shared MC (no TC) 
& 0.878 & 0.896 & 0.869 & 17 \\

\midrule
\textbf{\method{} (Ours)}
& \textbf{0.936} 
& \textbf{0.923}
& \textbf{0.921}
& \textbf{17} \\
\bottomrule
\end{tabular}
}
\vspace{-0.5cm}
\end{table}

\subsection{Quantitative and Qualitative Comparisons}

In both synthetic (\cref{tab:synthetic_single}) and real (\cref{tab:real_multiclass_avg}) settings, \method{} produces substantially higher-quality reconstructions than the competing approaches. As shown in~\cref{fig:qual_synthetic,fig:qual_real}, the reconstructed surfaces exhibit smooth and coherent motion across the sequence. This holds for both thick anatomical structures, such as the \textit{Heart}, and thin structures, such as \textit{Vein 1}. The 4D OReX and 4D CrossSDF adaptations produce reasonable reconstructions but retain characteristic artifacts. In 4D OReX, exploding gradients {of the} neural indicator function at surface boundaries produce mesh-extraction artifacts, whereas 4D CrossSDF exhibits hash-grid interpolation artifacts. CanFields produces visible laddering artifacts caused by the sparsity between cross-sectional observations. The na\"ive 4D SIREN baseline exhibits unstable optimization and struggles to capture thin or detailed geometry. Together with the ablation in~\cref{tab:ablation}, these results show that temporal frequency control and orientation consistency enable stable optimization and improve reconstruction on both synthetic / real datasets.

\begin{figure}[h!]
    \centering
    \includegraphics[width=\linewidth]{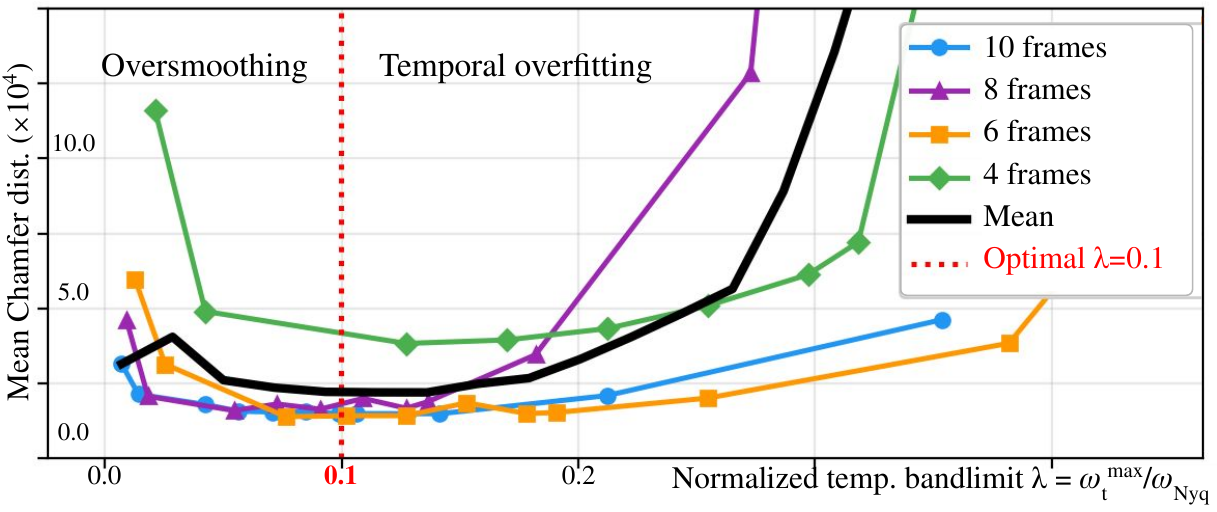}
    \vspace{-0.5cm}
    \caption{\textbf{Temporal bandlimit sensitivity.}
    Mean CD for 10 normalized temporal bandlimits and four
    temporal sampling densities. The mean performance is optimized near
    $\lambda=\omega_t^{\max}/\omega_{\mathrm{Nyq}}=0.1$, balancing temporal
    oversmoothing and overfitting.}
    \label{fig:normalized_bandlimit}
\end{figure}

\begingroup
\setlength{\columnsep}{10pt}
\begin{wraptable}[9]{r}{0.32\columnwidth}
    \centering
    \captionsetup{font=small,skip=2pt}
    \caption{Mean synthetic CD
    ($\times10^4$) and IoU using the adaptive bandlimit.}
    \label{tab:temporal_sampling}
    \footnotesize
    \addtolength{\tabcolsep}{-4pt}
    \begin{tabular}{ccc}
        \toprule
        $N_t$ & CD $\downarrow$ & IoU $\uparrow$ \\
        \midrule
        4  & 3.77 & 0.787 \\
        6  & 1.29 & 0.805 \\
        8  & 1.40 & 0.797 \\
        10 & \textbf{1.18} & \textbf{0.843} \\
        \bottomrule
    \end{tabular}
\end{wraptable}

\paragraph{Temporal bandlimit and sampling density.}
To select $\lambda$ in
$\omega_t^{\max}\!=\!\lambda\omega_{\mathrm{Nyq}}$
(see \cref{sec:architecture}), we sweep 10 candidates across four temporal sampling
densities, $N_t\in\{4,6,8,10\}$, over all synthetic data sequences.
As shown in~\cref{fig:normalized_bandlimit}, this experiment
empirically validates our choice of $\lambda=0.1$: the aggregate mean Chamfer
distance is minimized near $0.1$, and the optimum remains consistent across all
four temporal sampling densities. Values of $\lambda$ below $0.1$ oversmooth
the temporal evolution, whereas values above $0.1$ permit temporal overfitting.
At the selected adaptive bandlimit, \cref{tab:temporal_sampling} reports the
final mean CD/IoU at each sampling density. Even with only four training times,
\method{} outperforms the baselines in~\cref{tab:synthetic_single}, confirming
its robustness.
\par\endgroup

\begin{figure}[h!]
    \centering
    \includegraphics[width=\linewidth]{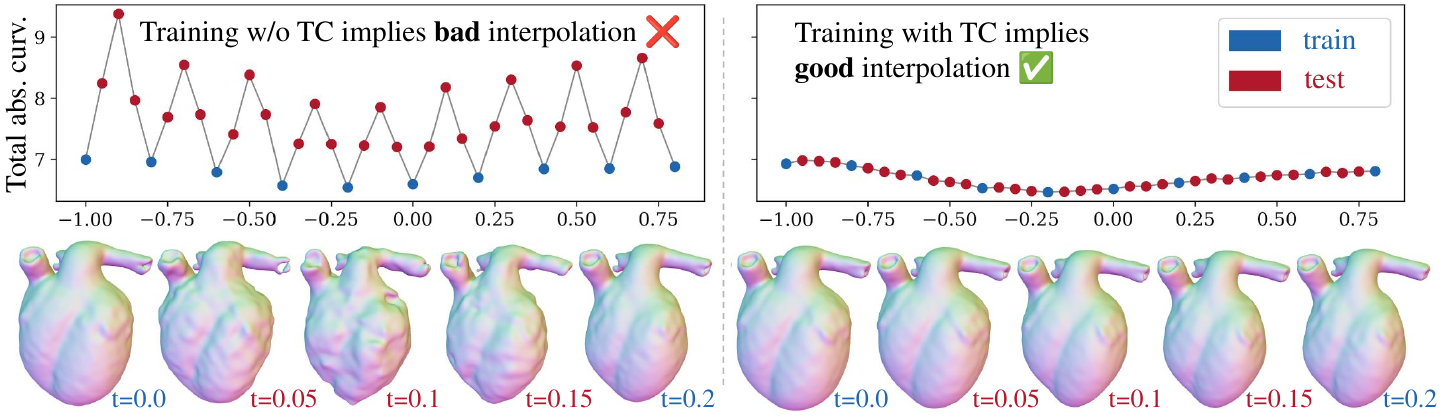}
    \caption{\textbf{Temporal control (TC) improves interpolation.}
    Total absolute surface curvature is evaluated at observed (blue) and
    held-out (red) times. Without TC, curvature oscillates
    between observations and the interpolated geometry is unstable. TC yields
    smooth curvature evolution and coherent intermediate surfaces. Bottom:
    reconstructions at selected times.}
    \label{fig:temporal_curvature}
    \vspace{-0.4cm}
\end{figure}

\paragraph{Temporal consistency.}
Fig.~\ref{fig:temporal_curvature} evaluates temporal stability using total
absolute surface curvature over all frames. Without temporal control, curvature
oscillates strongly between observed frames, reflecting unstable interpolated
geometry. Temporal control produces a smooth curvature trajectory through
held-out times and coherent surface evolution.

\begin{figure}[h!]
\centering
\begin{tikzpicture}
    \node[anchor=south west, inner sep=0, outer sep=0]
        (img) at (0,0) {
        \includegraphics[width=0.9\linewidth]{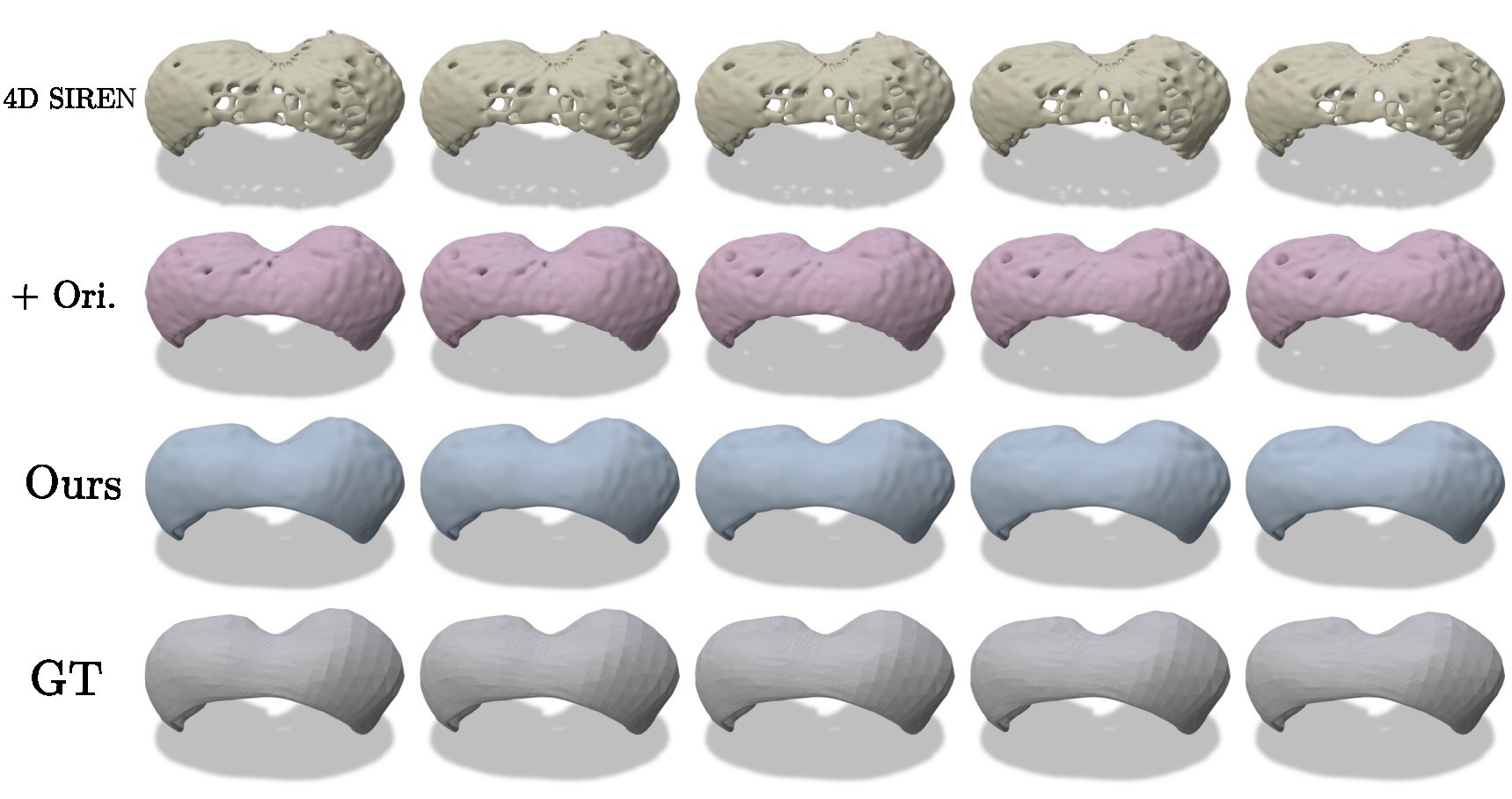}
    };

    \begin{scope}[x={(img.south east)}, y={(img.north west)}]
        \tikzset{methodlabel/.style={
            anchor=east,
            font=\footnotesize,
            text=black,
            fill=white,
            inner sep=1pt,
            minimum width=1.1cm,
            minimum height=4mm
        }}

        \node[methodlabel] at (0.1,0.875) {4D SIREN};
        \node[methodlabel] at (0.1,0.635) {+ Ori.};
        \node[methodlabel] at (0.1,0.390) {Ours};
        \node[methodlabel] at (0.1,0.145) {GT};
    \end{scope}
\end{tikzpicture}
\vspace{-0.2cm}
\caption{\textbf{Qualitative Ablation} We visualize the \textit{Diaphragm} reconstruction with na\"ive baseline (4D SIREN), and then add our \textit{orientation consistency loss} (Ori.), then full \method{} methodology with \textit{temporal frequency control}.}
\label{fig:qual_ablation}
\end{figure}

\paragraph{Ablation}
In~\cref{fig:qual_ablation} and~\cref{tab:ablation} we present an ablation of our temporal frequency control and orientation consistency loss components. Even on the simplest example \textit{Diaphragm}, a vanilla 4D SIREN network will produce holes between cross-sectional planes and suffer from unstable optimization. Adding orientation consistency loss and temporal frequency control allows the model to learn both thick structures, demonstrating both qualitatively / quantitatively.
\begin{table}[h!]
\centering
\caption{\textbf{Ablation study on synthetic data.}
Impact of temporal frequency control (TC) and orientation consistency (Ori).
Chamfer Distance (CD  $\times 10^{4} \, \downarrow$) and IoU ($\uparrow$) per structure and mean.
Higher IoU is better, lower CD is better.}
\vspace{-0.3cm}
\label{tab:ablation}
\setlength{\tabcolsep}{3pt}
\resizebox{0.65\linewidth}{!}{
\begin{tabular}{lcc|cc}
\toprule
\textbf{Setting} 
& \textbf{TC} & \textbf{Ori}
& \textbf{Mean CD} & \textbf{Mean IoU} \\
\midrule
4D SIREN
&  &  
& 5.09 & 0.684 \\

+ Ori 
&  & \checkmark 
& 1.88 & 0.767 \\

+ TC
& \checkmark & 
& 1.29 & 0.816 \\

\method{}
& \checkmark & \checkmark 
& \textbf{1.18} & \textbf{0.843} \\
\bottomrule
\end{tabular}
}
\end{table}

\section{Conclusion and Limitations}
We introduced \method{}, a unified multichannel 4D neural SDF framework that addresses an unexplored problem: reconstructing multiple temporally
evolving geometries directly from sparse cross-sections. \method{} jointly models space and time with dedicated temporal frequency control to produce stable, high-fidelity surface evolution, while its shared multichannel formulation
efficiently represents multiple anatomical structures within a single model.
This setting is often computationally intractable for existing methods that rely
on dense volumetric representations or per-frame reconstruction pipelines.
Experiments on synthetic and real medical datasets demonstrate these benefits
under sparse supervision and show that \method{} outperforms the evaluated
baselines, including adapted static methods.

Our approach is best suited to smooth, organically deforming shapes, which align
well with the continuous function representation of SIREN-based INRs. In
contrast, industrial CT data often contains sharp edges and piecewise-rigid
structures that may require alternative representations or specialized modeling
strategies. We also observe occasional topological flickering in very thin
structures, exposing the ongoing challenge of maintaining consistent topology
under large temporal changes and an important direction for future work. We hope
that this formulation opens new avenues for implicit modeling of dynamic anatomy
and evolving geometry from limited cross-sectional~data.
{
    \small
    \bibliographystyle{ieeenat_fullname}
    \bibliography{main}
}

\clearpage
\appendix
\begin{center}{\Large\bfseries Supplementary Material}\end{center}

\section{Proof of Proposition 1}\label{sec:proof}

A time dependent SIREN $f_\theta$ is a sinusoidal multi-layer perceptron (MLP) defined as the composition of $d{+}1$ layers:
\begin{equation}
f_\theta(\mathbf{x}, t) = \mathbf{L} \circ \mathbf{S}^d \circ \cdots \circ \mathbf{S}^0(\mathbf{x}, t), \quad \mathbf{S}^i(\mathbf{y}) = \sin\!\big(\mathbf{W}^i\mathbf{y} + \mathbf{b}^i\big),
\end{equation}
where $\mathbf{W}^i$ and $\mathbf{b}^i$ are the weights and biases of the $i$-th layer, and $\mathbf{L}$ is an affine output layer.
Let $\boldsymbol{\omega} := \mathbf{W}^0$ and $\boldsymbol{\varphi} := \mathbf{b}^0$ be the input frequencies and phase shifts. We decompose the frequencies as $\boldsymbol{\omega} = [\boldsymbol{\omega}_{\mathbf{x}}, \boldsymbol{\omega}_t]$, such that the input embedding becomes:
\begin{equation}
\mathbf{S}^0(\mathbf{x},t) = \sin\!\big(\boldsymbol{\omega}_{\mathbf{x}}\mathbf{x} + \boldsymbol{\omega}_t t + \boldsymbol{\varphi}\big).
\end{equation}

We now show that the space--time frequency structure of the input embedding is preserved through layer composition, meaning the frequency content of \emph{any} hidden neuron remains determined by the first-layer frequencies $\boldsymbol{\omega}$. We formalize this using the amplitude-phase expansion of SIRENs~\cite{novello2025tuning, yuce2022structured}.

\addtocounter{theorem}{-1}
\begin{theorem}
Every hidden neuron of a SIREN admits an expansion as a sum of sinusoidal terms of the form
\begin{equation}
A\; \sin\!\Big( \langle \mathbf{k}, \boldsymbol{\omega}_{\mathbf{x}} \rangle \mathbf{x} + \langle \mathbf{k}, \boldsymbol{\omega}_t \rangle t + \phi \Big),
\end{equation}
where $\mathbf{k}$ is an integer vector, the phase shift $\phi$ depends only on the biases, and the amplitudes $A$ depend only on the hidden weights of the network.
\end{theorem}

\begin{proof}
Let $\mathbf{z}:=(\mathbf{x},t)$ be the input coordinates. By TUNER~\cite{novello2025tuning}, every hidden neuron $h$ of the
SIREN admits a representation of the form
\[
h(\mathbf{z})
=
\sum A \,\sin\!\big(\langle \mathbf{k}, \boldsymbol{\omega}\rangle \mathbf{z} + \phi\big),
\]
for integer vectors $\mathbf{k}$, where $\phi$ depends only on the
biases and $A$ depends only on the hidden weights.
Now use the decomposition of the first-layer frequencies
$
\boldsymbol{\omega} = [\boldsymbol{\omega}_{\mathbf{x}}, \boldsymbol{\omega}_t].
$
Since $\mathbf{z}=(\mathbf{x},t)$, each phase term splits as
\[
\langle \mathbf{k}, \boldsymbol{\omega}\rangle \mathbf{z}
=
\langle \mathbf{k}, \boldsymbol{\omega}_{\mathbf{x}}\rangle \mathbf{x}
+
\langle \mathbf{k}, \boldsymbol{\omega}_t\rangle t.
\]
Substituting this into the expansion above yields
\[
h(\mathbf{x},t)
=
\sum A \,\sin\!\Big(
\langle \mathbf{k}, \boldsymbol{\omega}_{\mathbf{x}}\rangle \mathbf{x}
+
\langle \mathbf{k}, \boldsymbol{\omega}_t\rangle t
+
\phi
\Big).
\]
Therefore, every hidden neuron is a sum of terms of the form
\[
A\;\sin\!\Big(
\langle \mathbf{k}, \boldsymbol{\omega}_{\mathbf{x}}\rangle \mathbf{x}
+
\langle \mathbf{k}, \boldsymbol{\omega}_t\rangle t
+
\phi
\Big),
\]
with $\mathbf{k}$ integer, $\phi$ depending only on the biases, and
$A$ depending only on the hidden weights, as claimed.
\end{proof}

Following TUNER's theory, $\phi = \sum_{j<i}\langle\mathbf{k}^j, \mathbf{b}^j\rangle +\mathbf{b}^i$, where each $\mathbf{k}^j$ is a list of integers and $\mathbf{b^0}=\boldsymbol{\varphi}$.

\section{Dataset Details}\label{sec:datasets}
We provide additional details for both \textit{synthetic} (see~\Cref{tab:synth_datasets}) and \textit{real} (see~\Cref{tab:real_datasets}) datasets.
  \begin{table}[h!]                                              
  \centering                                       
  \caption{Synthetic datasets. Each consists of a single-class mesh sequence; 10 frames (every $\sim$4th) are used for training, the remaining ones are reserved for evaluation via Chamfer distance.}
  \label{tab:synth_datasets}
  \begin{tabular}{lcc}                                             
  \toprule                                                        
  Organ & GT frames & Training frames \\
  \midrule                                                    
  Fetal heart  & 37 & 10 \\
  Adult heart & 37 & 10 \\
  Diaphragm  & 37 & 10 \\
  Lungs & 37 & 10 \\
  Vein 1  & 37 & 10 \\
  Vein 2  & 37 & 10 \\
  \bottomrule
  \end{tabular}
  \end{table}

\begin{table*}[h!]                                        
  \centering                               
  \caption{Real 4D-CT patient datasets. Ground truth is NIfTI segmentation volumes;
  odd z-slices and odd time frames are withheld for spatial/temporal holdout evaluation.}
  \label{tab:real_datasets}                                         
  \begin{tabular}{lcp{9.5cm}}
  \toprule
  Patient & Classes & Organs \\
  \midrule
  101 & 8 & Heart, Left lung, Right lung, Esophagus, Spinal cord, Lymph node, Trachea, Tumour \\
  102 & 7 & Heart, Left lung, Right lung, Esophagus, Spinal cord, Lymph node, Tumour \\
  103 & 7 & Heart, Left lung, Right lung, Esophagus, Spinal cord, Lymph node, Tumour \\
  107 & 5 & Left lung, Right lung, Esophagus, Lymph node, Tumour \\
  108 & 5 & Left lung, Right lung, Esophagus, Lymph node, Tumour \\
  110 & 5 & Left lung, Right lung, Esophagus, Lymph node, Tumour \\
  \bottomrule
\end{tabular}
\end{table*}

\begin{table}[t]
\centering
\caption{Spatial bandlimit $\boldsymbol{\omega}_{\mathbf{x}}$ sensitivity analysis on the \textit{Heart} synthetic scene.
}
\begin{tabular}{ccc}
\toprule
$\boldsymbol{\omega}_{\mathbf{x}}$ & IoU $\uparrow$ & CD ($\times 10^{-4}$) $\downarrow$ \\
\midrule
0.1 & 0.932 & 3.70 \\
0.5 & 0.944 & 2.50 \\
1   & 0.957 & 1.53 \\
2   & 0.962 & \textbf{1.29} \\
4   & 0.959 & 1.49 \\
6   & 0.963 & 1.51 \\
10  & \textbf{0.966} & 1.34 \\
20  & \textbf{0.966} & 1.34 \\
\bottomrule
\end{tabular}
\label{tab:spatial_bandlimit}
\end{table}

\newpage
\section{Additional Results}\label{sec:additional}

\paragraph{Sensitivity analysis of spatial bandlimit.}
Table~\ref{tab:spatial_bandlimit} presents a sensitivity analysis of
$\boldsymbol{\omega}_{\mathbf{x}}$ on the \textit{Heart} synthetic scene, holding all other settings fixed.
It shows that $\boldsymbol{\omega}_{\mathbf{x}}=10$ yields the best IoU and a CD comparable to the best obtained, and also that $\boldsymbol{\omega}_{\mathbf{x}}>10$ does not affect the result.

\begin{figure*}[h!]
    \centering
    \includegraphics[width=1\linewidth]{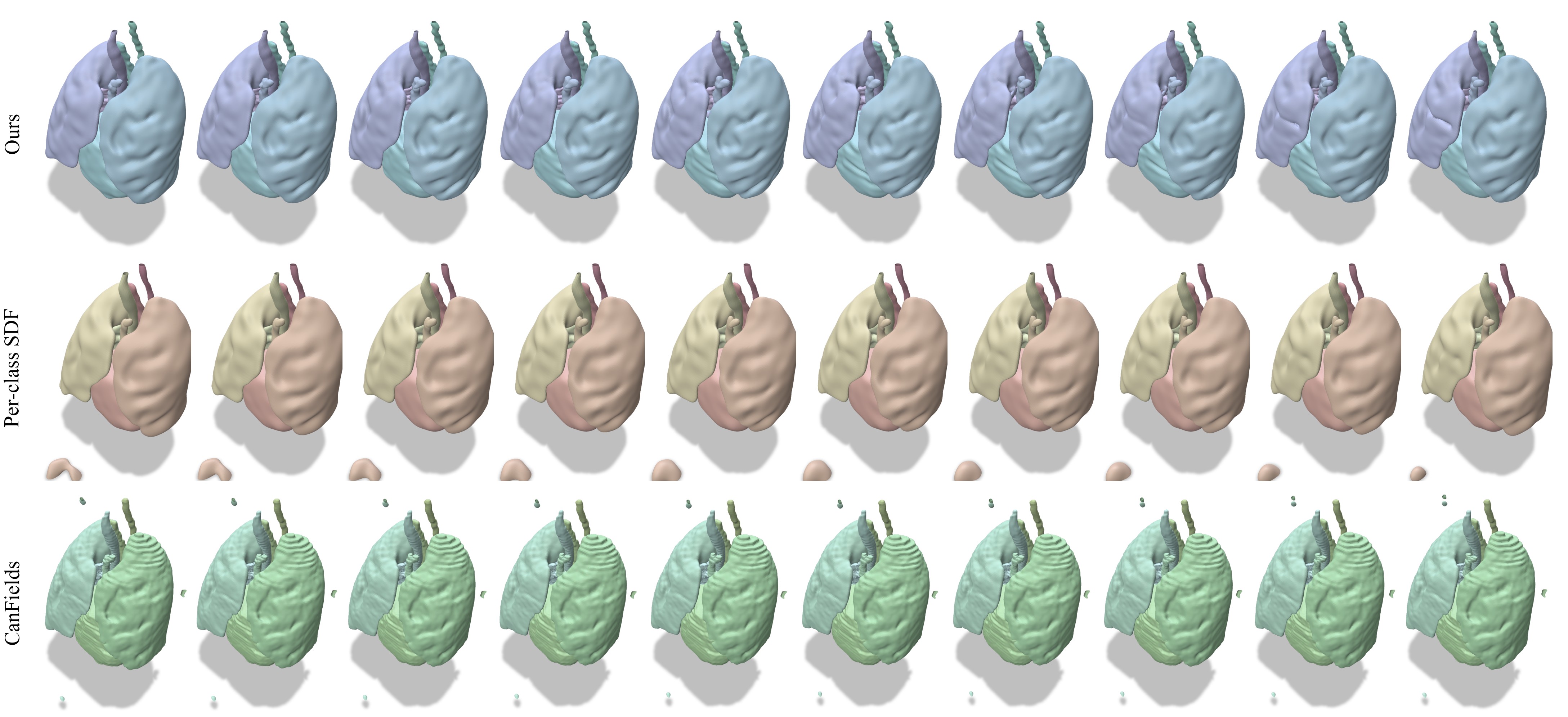}
    \caption{Patient 101 of the Real CT scan dataset. We observe that training independent SDFs which sum to the same total number of parameters ($200K$) has a smooth appearance which misses details.}
    \vspace{1.0cm}
    \label{fig:indepedent_sdfs}
\end{figure*}

\paragraph{Independent SDF Ablation.} In~\Cref{fig:indepedent_sdfs} we present qualitative results for Patient 101 of the real CT scan dataset. We observe that training independent SDFs for each class achieves inferior smoothed reconstruction. Note that we match the total number of parameters across all independent SDFs to that of \method{}, our multi-class approach ($200K$). This highlights how weight sharing is an effective strategy when reconstructing multiple organs with correlated motions.

\begin{figure*}[h!]
    \centering
~~    \includegraphics[width=1\linewidth]{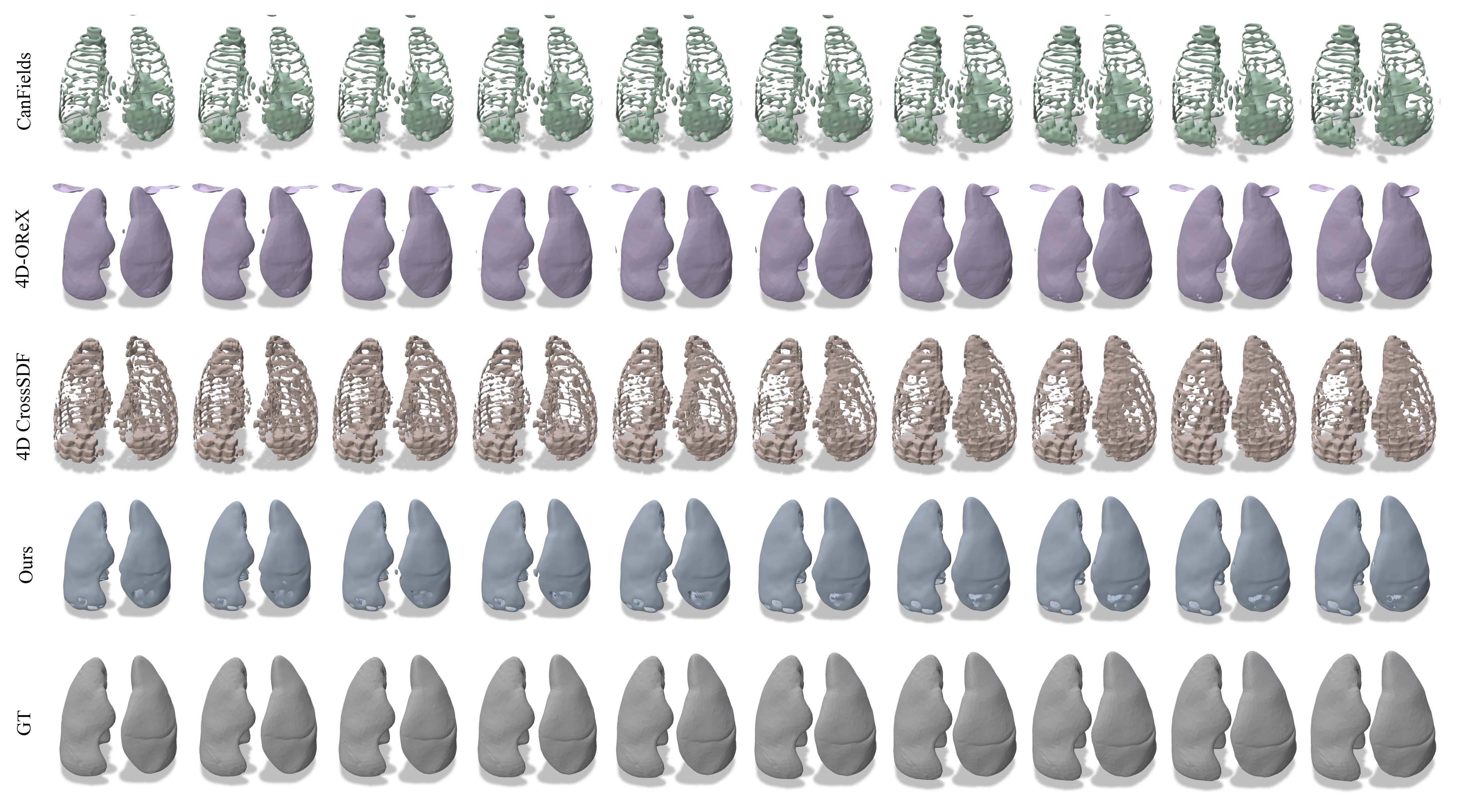}
    \caption{Lungs scene of the synthetic dataset. Thin walls of the lung structure are challenging to reconstruct, resulting in failure to interpolate.}
    \label{fig:lungs}
\end{figure*}

\paragraph{Failure Case.} We present a failure case of \method{} in~\Cref{fig:lungs}. The synthetic \textit{Lungs} scene appears simple, but has very thin walls. This presents a challenging case of a low-volume thin shell. For both 4D CrossSDF and CanFields, this results in complete failure to interpolate the structure and clearly reveals the cross-sectional input planes. 4D OReX and \method{} achieve better interpolation of the surface but still retains some interpolation gaps.

\begin{figure*}[h!]
    \centering
    \includegraphics[width=1\linewidth]{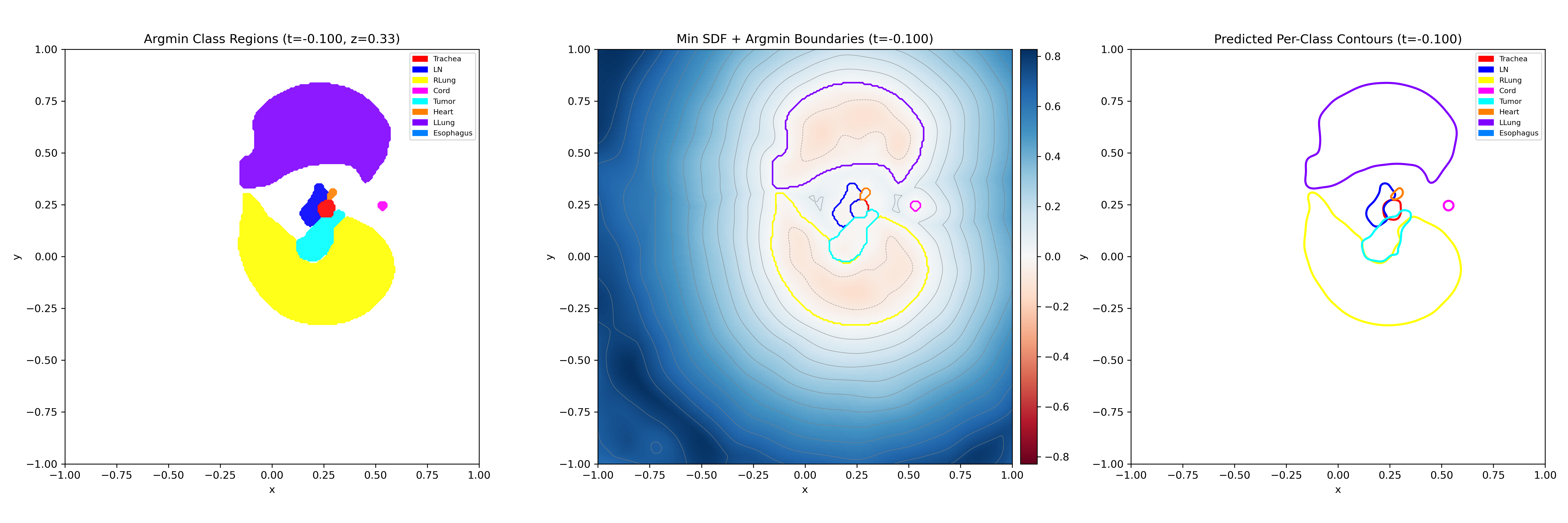}
    \caption{(Left) Non-overlapping classification of regions recovered from DynaSlice prediction using $\text{argmin}$ function. (Middle) Class-boundaries superimposed on non-overlapping SDF recovered by the taking the minimum value across SDF channels. (Right) DynaSlice output, with overlapping segmentation.} 
    \label{fig:non-overlap}
\end{figure*}

\paragraph{Non-overlapping Reconstructions.}
In \cref{eq:argmin}, we describe how non-overlapping reconstructions can be extracted from \method{} by classifying any point in space-time as the class with the minimum SDF value. In~\Cref{fig:non-overlap} we visualize these class boundaries and distance function recovered with this technique. Non-overlapping geometries may be of interest to practitioners who require physically realistic multi-organ reconstructions with defined boundaries between organs. For the real CT dataset provided, the ground-truth segmentations are overlapping. \method{} provides an elegant solution for recovering both overlapping and non-overlapping geometries.

\paragraph{Temporal consistency.}
Table~\ref{tab:synth_cd_temporal_std} brings mean and standard deviation (std) of CD across time for the 27 test time steps of the synthetic benchmark.
Time-averaged metrics can hide isolated poor frames, whereas their temporal std quantify how strongly reconstruction accuracy varies across the sequence.
Reported jointly with the means, low stds together with low CD show that accuracy remains consistent across frames rather than being driven by only a subset of times.

\begin{table*}[t]
\centering
\caption{Temporal consistency of reconstruction error on the synthetic benchmark. Chamfer Distance (CD $\times 10^{4}$ $\downarrow$) evaluated on the 27 held-out timesteps, reported as mean $\pm$ standard deviation across time.}
\label{tab:synth_cd_temporal_std}
\resizebox{\textwidth}{!}{%
\begin{tabular}{lcccccc}
\toprule
Method & Lungs & Diaphragm & Heart & Vein 1 & Vein 2 & Mean \\
\midrule
4D OReX & 2.35\,$\pm$\,0.381 & 0.739\,$\pm$\,0.450 & 3.58\,$\pm$\,4.39 & 7.75\,$\pm$\,1.38 & 19.4\,$\pm$\,0.809 & 6.76\,$\pm$\,1.48 \\
4D CrossSDF & 10.9\,$\pm$\,1.45 & 0.977\,$\pm$\,0.286 & 1.82\,$\pm$\,0.473 & 5.83\,$\pm$\,1.02 & 7.68\,$\pm$\,2.46 & 5.45\,$\pm$\,1.14 \\
CanFields & 14.6\,$\pm$\,0.488 & 1.96\,$\pm$\,0.0922 & 4.80\,$\pm$\,0.907 & 6.03\,$\pm$\,0.696 & 3.24\,$\pm$\,0.745 & 6.13\,$\pm$\,0.586 \\
4D SIREN & 6.11\,$\pm$\,0.360 & 2.57\,$\pm$\,0.111 & 12.0\,$\pm$\,1.52 & 2.65\,$\pm$\,1.44 & 2.47\,$\pm$\,1.43 & 5.17\,$\pm$\,0.974 \\
DynaSlice & \textbf{1.58\,$\pm$\,0.129} & \textbf{0.633\,$\pm$\,0.00475} & \textbf{1.41\,$\pm$\,0.501} & \textbf{1.25\,$\pm$\,0.980} & \textbf{1.56\,$\pm$\,1.56} & \textbf{1.29\,$\pm$\,0.634} \\
\bottomrule
\end{tabular}
}
\end{table*}

\section{Implementation Details}\label{sec:implementation}
Please refer to~\Cref{tab:hyperparams} for a breakdown of the model hyperparameter settings. Regarding the specific hyperparameters of \method, we adopted the following values: $\lambda_s=1,000$, $\lambda_n=100$, $\lambda_d=100$, $\lambda_e=50$, and $\lambda_m=10$.
Regarding \method's sampling strategy, for single-class synthetic scenes each training batch contains $125,000$ random contour samples and $125,000$ random off-surface samples uniformly distributed along the training timesteps.
For multi-class real data, we use $10,000$ contour samples and $10,000$ off-surface samples for each class.
All the contour and off-surface samples are employed to compute the regularization term $\mathscr{R}$ defined in \cref{eq:loss_reg}.
The normal vector of each contour sample is obtained as follows.
Consider a contour $\mathcal{C}_i$ composed by a set of edges $\{e_i^j\}$ that belong to a plane $\mathrm{\Pi}(\mathcal{C}_i)$.
Then, the normal vector of a sample $\mathbf{x}  \in \mathcal{C}_i$ is given by the cross-product between the normal of $\mathrm{\Pi}(\mathcal{C}_i)$ and the direction vector of the edge $e_i^j$ such that $\mathbf{x} \in e_i^j$.

\begin{table}[t]
\centering
\caption{Hyperparameter summary for each evaluated configuration.
$^\dagger$Independent SDFs trains one model per structure; parameters shown are per-model.}
\label{tab:hyperparams}

\setlength{\tabcolsep}{2pt} %

\footnotesize
\begin{tabular}{lcccccc}
\toprule
Run & \multicolumn{2}{c}{Bandlimit} & Output & Total & Epochs & Train \\
    & $xyz$ & $t$ & classes & Params & & frames \\
\midrule
\multicolumn{7}{l}{\textit{Real}} \\
\method{} & 10 & 1 & 5--8 & $\sim$200K & 100 & 5 \\
Independent SDFs$^\dagger$ & 10 & 1 & 1 & $\sim$25K & 100 & 5 \\
\midrule
\multicolumn{7}{l}{\textit{Synthetic}} \\
\method{} & 10 & 1 & 1 & $\sim$200K & 100 & 10 \\
4D SIREN & 30 & 30 & 1 & $\sim$200K & 100 & 10 \\
4D SIREN + Ori & 30 & 30 & 1 & $\sim$200K & 100 & 10 \\
\bottomrule
\end{tabular}
\end{table}

\subsection{Baseline Details}\label{sec:baselines}
For both the 4D OReX and 4D CrossSDF baselines, we obtain a time embedding using the Fourier positional encoding popularized by NeRF~\cite{mildenhall2020nerf}. Specifically, we use 5 learnable frequencies concatenated with the original time input. This embedding is then added to the input of the original OReX~\cite{sawdayee2023orex} MLP, as well as to the SDF MLP used by CrossSDF~\cite{walker2025crosssdf}.

\end{document}